\documentclass[lettersize,journal]{IEEEtran}
\usepackage{amsmath,amssymb,amsfonts,amsthm}
\usepackage{array}
\usepackage{textcomp}
\usepackage{stfloats}
\usepackage{url}
\usepackage{tabularx}
\usepackage{booktabs}
\usepackage{graphicx}
\usepackage{cite}
\usepackage{multirow}
\usepackage{xcolor}
\usepackage[hidelinks]{hyperref}

\newtheorem{proposition}{Proposition}
\makeatletter
\def\subsection{\@startsection{subsection}{2}{\z@}%
  {1.0ex plus 0.2ex minus 0.2ex}
  {0.5ex plus 0.1ex minus 0ex}
  {\normalfont\normalsize\itshape}}
\makeatother
\begin{document}
\bstctlcite{BSTcontrol}
\title{Compute-Efficient Continual Adaptation of Elastic RAN Neural Networks via Physical Measurements}
\author{
Kuiyuan Ding, \textit{Student Member, IEEE},
Caili Guo, \textit{Senior Member, IEEE},
Yang Yang, \textit{Senior Member, IEEE},\\
Jiangbo Dong,
Dong Wei,
and Meng Zhang%
\thanks{
Kuiyuan Ding, Caili Guo, and Yang Yang are with the Beijing Key Laboratory of Network System Architecture and Convergence, School of Information and Communication Engineering, Beijing University of Posts and Telecommunications, Beijing 100876, China
(e-mail: \{dingkuiyuan, guocaili, yangyang01\}@bupt.edu.cn).}
\thanks{
Jiangbo Dong is with China Mobile Design Institute Co., Ltd., Beijing 100080, China
(e-mail: dongjiangbo@cmdi.chinamobile.com).}
\thanks{
Dong Wei and Meng Zhang are with the Institute of Information Engineering, Chinese Academy of Sciences, Beijing 100085, China
(e-mail: \{weidong, zhangmeng\}@iie.ac.cn).}%
\vspace{-24pt}}
\maketitle

\begin{abstract}
Deploying neural networks (NNs) in radio access networks (RANs) requires continual adaptation to evolving wireless environments while supporting inference under varying computational budgets. However, existing adaptation methods often incur substantial update computation or rely on architecture-dependent representations, limiting their applicability to elastic NNs. This paper proposes PhyLiteAdapt, a compute-efficient continual adaptation framework that \textcolor{black}{exploits wireless physical measurements to establish a common adaptation space across elastic subnetworks. To accommodate heterogeneous subnetwork adaptation requirements, PhyLiteAdapt augments a frozen elastic backbone with a parameterized shared analytic adaptation branch, which is incrementally updated through sufficient statistics without historical training-data replay or backpropagation.} Under common quadratic fitting conditions, we prove that the optimal shared readout equals the mean of independently optimized readouts and characterize the excess fitting loss induced by sharing. \textcolor{black}{The affine structure of the optimal readout further separates high-dimensional readout learning from residualization selection. To determine effective adaptation configurations, we derive a heterogeneity-aware analytical reference for residualization and calibrate fusion coefficients under native task metrics.} Experiments on wireless localization, beam selection, and OFDM channel estimation show that PhyLiteAdapt reduces cumulative update FLOPs by 24.3\%--36.9\% compared with RanPAC, while reducing the family-mean localization error by 43.5\%, RSS loss by 0.330 dB, and NMSE by 0.141 dB, respectively.
\end{abstract}

\begin{IEEEkeywords}
Analytic continual learning, continual adaptation, elastic neural networks, radio access networks.
\end{IEEEkeywords}

\section{Introduction}

Artificial intelligence (AI), particularly neural networks (NNs), has emerged as a promising approach for radio access network (RAN) functions such as channel state information (CSI) processing, beam management, and wireless positioning, as reflected in recent 3GPP standardization efforts~\cite{3gpp_tr38843}. By learning nonlinear mappings from wireless physical measurements to task outputs, NNs provide data-driven alternatives or complements to model-based signal processing. However, practical RAN deployment is governed by two fundamental operating conditions. First, RAN platforms operate under stringent timing limits and constrained, variable computing budgets across heterogeneous hardware and fluctuating network loads~\cite{maxenti2024scaloran}. Second, wireless environments are inherently dynamic. User mobility, blockage, and interference fluctuations continually alter propagation and induce distribution shifts between offline training and online deployment~\cite{kong2025representation}.

These distribution shifts degrade NNs trained on historical wireless data, making continual adaptation necessary to sustain task performance. However, updating NNs solely on newly arriving data can cause catastrophic forgetting of previously encountered channel conditions. Continual learning (CL) addresses this issue by assimilating new domain knowledge while preserving prior capabilities. Recent studies have explored CL and online adaptation across representative RAN tasks, including CSI feedback via weight regularization~\cite{inoue2024dtl} and generative replay~\cite{liu2026generative}, over-the-air online learning for MIMO-OFDM channel estimation~\cite{xu2025learning}, and vision-aided beam selection under evolving user types and codebooks~\cite{raha2025lifelong}.

Despite mitigating accuracy loss under data distribution drift, most wireless CL methods rely on gradient-based optimization coupled with regularization or replay~\cite{inoue2024dtl,liu2026generative}, requiring iterative forward and backward passes as new data arrive. Parameter-efficient fine-tuning reduces the number of trainable parameters yet still incurs backpropagation overhead~\cite{hu2022lora}. In RAN systems, such update computation competes directly with time-critical network functions for limited platform resources~\cite{maxenti2024scaloran}. Analytic CL methods such as RanPAC avoid backpropagation by updating prediction heads in closed form via accumulated statistics over fixed feature extractors~\cite{mcdonnell2023ranpac}, offering an attractive direction for low-cost adaptation in resource-constrained RAN systems.

Beyond adaptation overhead, resource constraints also govern NN inference in RAN systems. Fixed-size NNs offer limited flexibility under diverse hardware budgets and latency targets. Elastic inference addresses this limitation by enabling a single weight-sharing NN to support subnetworks of varying widths and depths~\cite{yu2019slimmable,cai2020once}. By selecting subnetworks matched to available inference budgets, elastic NNs enable flexible trade-offs between task accuracy and computational cost~\cite{cai2020once,ma2024dynamic}, making them well suited to heterogeneous RAN platforms with fluctuating resource availability.

\textcolor{black}{However, existing continual adaptation methods are primarily designed for NNs with fixed architectures and do not directly address the adaptation requirements of an entire elastic subnetwork family.} Updating only the full-sized NN under new wireless conditions does not guarantee comparable performance gains for smaller weight-sharing subnetworks, whereas adapting and maintaining each subnetwork independently introduces redundant computation and storage overhead. \textcolor{black}{A promising alternative is to learn adaptation knowledge that can be shared across elastic subnetworks, thereby reducing update overhead while preserving the original elastic structure. Nevertheless, existing analytic adaptation methods typically rely on architecture-dependent intermediate representations, making such knowledge sharing difficult across subnetworks with different widths and depths.}

\textcolor{black}{To overcome this limitation, we explore the use of wireless physical measurements as a common carrier of adaptation knowledge across elastic subnetworks.} Although their statistical distributions may change under varying wireless conditions, RAN inputs such as CSI retain task-specific physical structures across the antenna, frequency, and time domains. More importantly, these measurements are independent of the structure of an elastic network. Constructing fixed representations directly from physical measurements therefore provides a common feature space for shared adaptation across heterogeneous subnetworks. \textcolor{black}{This opens up the possibility of decoupling adaptation updates from elastic network structures and reusing adaptation knowledge across the entire subnetwork family. However, establishing a common feature space is only a prerequisite for shared adaptation. Despite performing the same RAN task, elastic subnetworks generally exhibit heterogeneous pretrained predictions and thus different residual adaptation requirements. Directly fitting task targets enables knowledge sharing but does not explicitly exploit pretrained predictions in the adaptation objective, whereas fitting subnetwork-specific residuals compromises the computational benefits of sharing. Moreover, the effectiveness of shared adaptation depends on both the knowledge learned from physical measurements and its integration with pretrained subnetwork predictions. Their respective contributions may vary across subnetworks, wireless environments, and RAN tasks, while quadratic fitting objectives may not align with native task metrics.} These considerations give rise to two specific challenges:

\textcolor{black}{\emph{Challenge 1: How can shared adaptation knowledge be efficiently constructed and incrementally updated to accommodate heterogeneous subnetwork adaptation requirements?}}

\textcolor{black}{\emph{Challenge 2: How can shared adaptation targets and fusion configurations be determined to achieve effective adaptation across heterogeneous subnetworks under native task metrics?}}

Motivated by these observations, we propose \emph{PhyLiteAdapt} for compute-efficient continual adaptation of elastic RAN NNs. \textcolor{black}{PhyLiteAdapt exploits wireless physical measurements to decouple adaptation knowledge learning from elastic network structures. To address the first challenge, we develop a parameterized shared incremental analytic adaptation mechanism that accommodates heterogeneous adaptation requirements without historical training-data replay or backpropagation. To address the second challenge, we develop a heterogeneity-aware residualization and task-aware fusion mechanism to determine effective adaptation configurations under native task metrics.} Our main contributions are summarized as follows:

\begin{itemize}

\item We propose PhyLiteAdapt, a compute-efficient continual adaptation framework for elastic RAN NNs. By constructing representations directly from wireless physical measurements, PhyLiteAdapt establishes a common adaptation space across heterogeneous subnetworks. It augments a frozen elastic backbone with a shared analytic adaptation branch, allowing common adaptation knowledge to be learned and reused across the subnetwork family while preserving the original elastic structure.

\item \textcolor{black}{To accommodate heterogeneous adaptation requirements with low update overhead,} we develop a shared incremental analytic adaptation mechanism in which a residualization coefficient interpolates between direct target fitting and shared residual fitting. Under common quadratic fitting conditions, we prove that the optimal shared readout equals the arithmetic mean of independently optimized subnetwork readouts and characterize the sharing-induced excess fitting loss in terms of residualization and subnetwork prediction heterogeneity. Furthermore, we exploit the affine structure of the optimal readout to separate high-dimensional readout learning from residualization selection, avoiding repeated readout fitting.

\item \textcolor{black}{To determine effective adaptation configurations, we develop a heterogeneity-aware residualization and task-aware fusion mechanism. By decomposing the family-mean squared prediction risk under target-matched fusion, we derive a heterogeneity-aware analytic reference to guide residualization selection. The residualization and fusion configurations are subsequently determined under native task metrics through candidate evaluation and calibration.}

\end{itemize}

Experiments on three representative RAN tasks, including wireless localization, beam selection, and OFDM channel estimation, demonstrate that PhyLiteAdapt maintains favorable performance--computation Pareto fronts across elastic subnetworks throughout continual adaptation, while requiring less than 5\% of the cumulative update FLOPs of joint training on all observed data.

\section{Related Work}

\subsection{Gradient-Based Continual Adaptation in Wireless Networks}

Gradient-based continual adaptation has been studied for a range of wireless tasks. Replay-based methods retain representative historical observations to reduce forgetting during beamforming adaptation~\cite{zhou2023clbnn}. Similarity-aware sample selection has also been used for domain-incremental wireless localization~\cite{raichur2025dil}. For CSI feedback, generative replay replaces stored channel samples with synthetic data from a learned generative model~\cite{liu2026generative}. Other approaches preserve previous knowledge through representation-based learning for channel estimation~\cite{kong2025representation} or constrain parameter updates using historical feature subspaces for wireless resource allocation~\cite{liu2025nullspace}. These studies demonstrate several ways to adapt neural networks to evolving wireless conditions while mitigating performance degradation on previously encountered environments.

Parameter-efficient fine-tuning offers another way to reduce adaptation overhead. For instance, low-rank adaptation (LoRA) has been applied to online hybrid beamforming by updating a small set of trainable parameters while freezing the pretrained backbone~\cite{jabbarvaziri2025lora}. Nevertheless, reducing the number of trainable parameters does not necessarily eliminate the cost of iterative forward and backward computations. Repeated adaptation can also incur optimizer-state, rehearsal-buffer, and validation costs across data-arrival stages. These methods also primarily evaluate fixed network configurations. Consequently, their results do not directly establish the complete update-cost trade-off for a family of elastic subnetworks.

\subsection{Gradient-Free and Analytic Continual Adaptation}

Gradient-free updating provides an alternative to iterative backpropagation. In wireless communications, pilot-based channel estimators can fit linear mappings through closed-form least squares~\cite{mei2021lml}, while reservoir computing uses fixed nonlinear states and least-squares readouts for online receive processing~\cite{zhou2022mmrc}. For evolving Wi-Fi localization environments, Zhang \textit{et al.} combine online deep-feature augmentation with sequential analytic updates and an adaptive forgetting mechanism~\cite{zhang2025oselm}. These methods establish the relevance of analytic updating to wireless measurements, although per-frame online estimation and multi-environment continual adaptation represent different learning settings.

Analytic continual learning has also been developed in the broader machine-learning literature. ACIL uses recursive analytic updates to preserve accumulated class knowledge~\cite{zhuang2022acil}. RanPAC combines pretrained features, fixed random projections, and accumulated statistics to update a classifier without repeated backbone training~\cite{mcdonnell2023ranpac}. F-OAL further studies forward-only recursive least-squares updates for streaming class-incremental learning~\cite{zhuang2024foal}, while LoRanPAC addresses the numerical conditioning of incremental random-feature learning through truncated singular-value decomposition~\cite{peng2025loranpac}. Analytic fitting still entails statistical storage, matrix solves, and model selection, especially with high-dimensional outputs. These methods provide important foundations for low-cost updates, but primarily study analytic prediction heads built on a fixed encoder, rather than shared adaptation across width- and depth-variable subnetworks.

Related efforts have considered adaptation of weight-sharing elastic networks. SlimDA jointly adapts a width-slimmable network family in a single target-domain adaptation setting~\cite{meng2022slimda}. TinyTTA enables continuous test-time adaptation with early-exit submodules on resource-constrained devices~\cite{jia2024tinytta}. The former does not study sequential multi-environment retention, while the latter focuses on depth-based exits and uses gradient updates. Thus, a distinct challenge remains in combining low-cost continual updating with effective inference across an entire width-and-depth elastic RAN model family. This work addresses that challenge through measurement-driven shared incremental analytic adaptation and heterogeneity-aware, task-aware fusion.
\section{PhyLiteAdapt}

\subsection{Problem Formulation and Challenges}
\label{subsec:problem_formulation}

Consider a pretrained elastic neural network deployed for a RAN task $\tau$. Its subnetworks share parameters and are indexed by $\mathcal{S}=\mathcal{W}\times\mathcal{H}$, where $\mathcal{W}$ and $\mathcal{H}$ denote the supported width and depth configurations, respectively. Let $f_s^0(x)$ denote the pretrained prediction of subnetwork $s\in\mathcal{S}$, and define the pretrained subnetwork family as $\mathcal{F}^0=\{f_s^0:s\in\mathcal{S}\}$.

We consider a supervised domain-incremental adaptation setting in which the RAN task and its output space remain unchanged, while the wireless data distribution evolves over successive stages. Labeled wireless data arrive sequentially in batches $\{\mathcal{D}_t\}_{t=0}^{T}$, where $\mathcal{D}_0$ represents the initial training environment and each batch $\mathcal{D}_j$ is drawn from a distribution $P_j$ over input--target pairs $(x,y)$. At adaptation stage $t\geq 1$, the adaptation process produces an updated predictor family $\mathcal{F}_t=\{\hat{f}_{t,s}:s\in\mathcal{S}\}$, where $\hat{f}_{t,s}$ denotes the adapted predictor of subnetwork $s$.

We define the seen-domain risk of subnetwork $s$ at stage $t$ as
\begin{equation}\label{eq:seen_risk}
    R_{t,s}(\hat{f}_{t,s})
    =
    \frac{1}{t+1}
    \sum_{j=0}^{t}
    \mathbb{E}_{(x,y)\sim P_j}
    \left[
        \ell_\tau(\hat{f}_{t,s}(x),y)
    \right],
\end{equation}
where $\ell_\tau$ denotes the task-specific evaluation loss. To characterize the overall adaptation performance across the elastic subnetwork family, we define the family-mean task risk as
\begin{equation}\label{eq:family_risk}
    \mathcal{R}_t(\mathcal{F}_t)
    =
    \frac{1}{K}
    \sum_{s\in\mathcal{S}}
    R_{t,s}(\hat{f}_{t,s}),
\end{equation}
where $K=|\mathcal{S}|$ denotes the number of elastic subnetworks. 
In continual adaptation, previously observed training samples are no longer accessible after their corresponding adaptation stages. Historical information can only be retained through an adaptation state $\mathcal{M}_{t-1}$, which may include the retained model parameters, accumulated training statistics, and a limited validation cache. Accordingly, the adapted predictor family at stage $t$ must be constructed using only the newly arriving batch $\mathcal{D}_t$ and the retained adaptation state $\mathcal{M}_{t-1}$. Moreover, adaptation must preserve the original elastic inference structure, i.e., all subnetworks supported by the pretrained network should remain available after adaptation.

Let $\mathfrak{F}_t(\mathcal{D}_t,\mathcal{M}_{t-1})$ denote the set of predictor families that can be constructed using only the current batch and the retained adaptation state. The continual adaptation problem at stage $t$ is formulated as
\begin{equation}\label{eq:adapt_problem}
\begin{aligned}
    \min_{\mathcal{F}_t}\quad
    &\mathcal{R}_t(\mathcal{F}_t)\\
    \mathrm{s.t.}\quad
    &\mathcal{F}_t\in\mathfrak{F}_t(\mathcal{D}_t,\mathcal{M}_{t-1}),\\
    &\operatorname{Conf}(\mathcal{F}_t)=\mathcal{S},
\end{aligned}
\end{equation}
where $\operatorname{Conf}(\mathcal{F}_t)$ denotes the set of elastic configurations supported by the adapted predictor family. Problem~\eqref{eq:adapt_problem} specifies the task-performance objective of continual adaptation under historical information access and elastic structure preservation constraints.

Beyond these requirements, practical RAN deployment imposes an essential requirement of low update computational overhead. Unlike task risk, which is determined by the adapted predictor family, update computation depends on the adaptation procedure used to obtain it. Since adaptation competes with time-critical network functions for limited computational resources, our objective is to develop a computationally efficient adaptation mechanism that achieves favorable task performance for the problem formulated in~\eqref{eq:adapt_problem}.

\textcolor{black}{To this end, we exploit wireless physical measurements to establish a common adaptation space across elastic subnetworks. Within this space, two challenges arise: (i) efficiently constructing and incrementally updating shared adaptation knowledge to accommodate heterogeneous subnetwork adaptation requirements, and (ii) determining effective shared adaptation targets and fusion configurations under native task metrics. PhyLiteAdapt addresses these challenges through shared incremental analytic adaptation and heterogeneity-aware residualization with task-aware fusion, respectively.}



\subsection{Overall Architecture}
\label{subsec:overall_architecture}

\begin{figure*}[t]
    \centering
    \includegraphics[width=\linewidth]{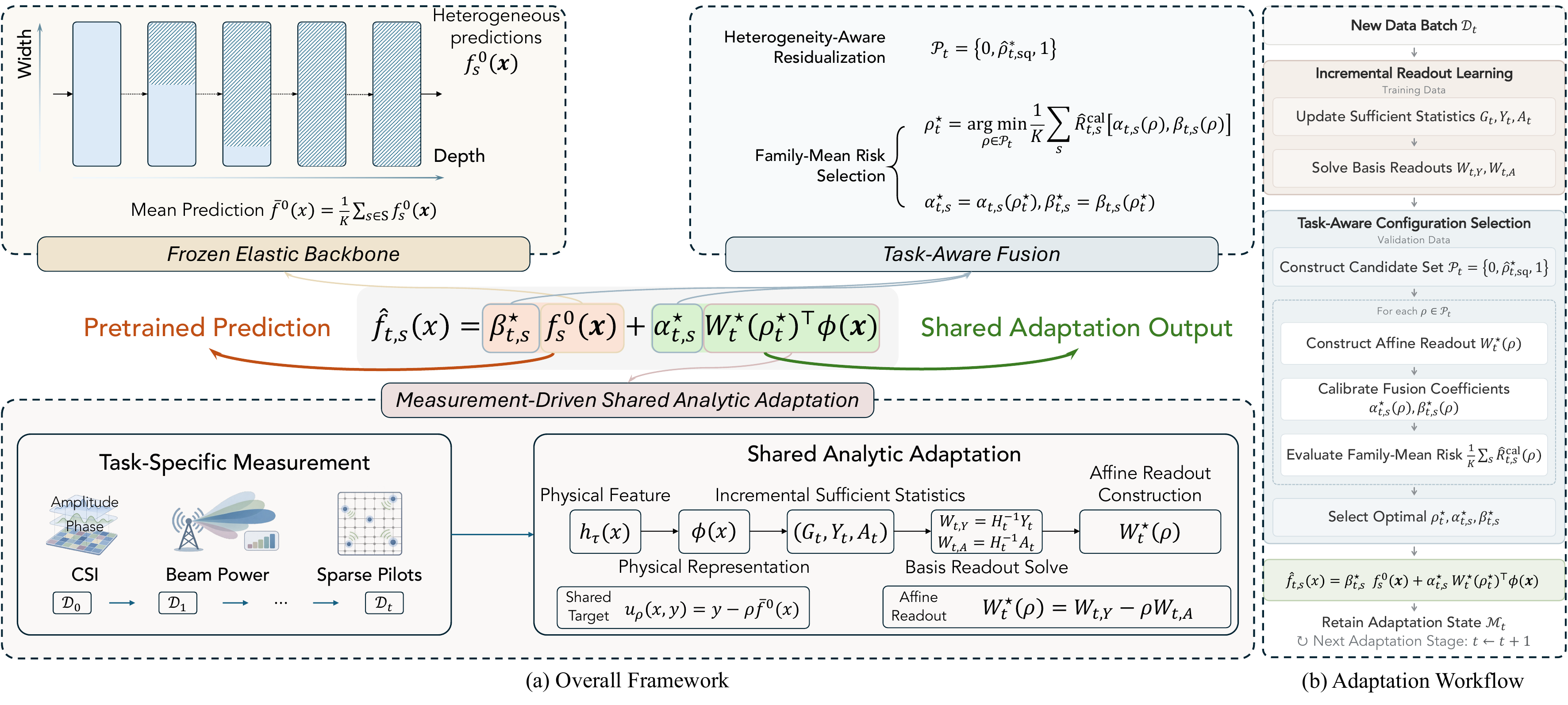}
    \caption{The overall architecture of PhyLiteAdapt.}
    \label{fig:framework}
\end{figure*}

PhyLiteAdapt employs a measurement-driven analytic adaptation branch shared across all subnetworks of an elastic neural network, enabling computationally efficient adaptation to evolving wireless environments. The underlying motivation is that subnetworks derived from the same pretrained elastic network share model parameters and perform the same RAN task. Although their pretrained predictions and adaptation requirements may differ, they can still benefit from common adaptation knowledge under wireless distribution shifts. Instead of independently adapting each subnetwork, PhyLiteAdapt learns shared adaptation knowledge from physical measurements and calibrates its integration with subnetwork predictions.

As illustrated in Fig.~\ref{fig:framework}, the adapted prediction of subnetwork $s$ at stage $t$ is formulated as
\begin{equation}\label{eq:adapted_prediction}
    \hat{f}_{t,s}(x)
    =
    \beta_{t,s}f_s^0(x)
    +
    \alpha_{t,s}W_t^\star(\rho)^\top\phi(x),
\end{equation}
where $\phi(x)\in\mathbb{R}^D$ is a fixed representation constructed from wireless physical measurements, and $W_t^\star(\rho)\in\mathbb{R}^{D\times q}$ denotes the analytically optimized shared readout that maps $\phi(x)$ to the $q$-dimensional task output space. The residualization coefficient $\rho$ controls the construction of the shared adaptation target, whereas the fusion coefficients $\alpha_{t,s}$ and $\beta_{t,s}$ regulate the contributions of the shared adaptation output and the pretrained prediction, respectively. Specifically, PhyLiteAdapt comprises three main components.

\subsubsection{Frozen Elastic Backbone}

The pretrained elastic network is kept frozen throughout continual adaptation, preserving its original elastic and parameter-sharing structure. Freezing the backbone eliminates the need for gradient-based parameter updates of the elastic network during continual adaptation.

\subsubsection{Measurement-Driven Shared Analytic Adaptation}

Instead of relying on subnetwork-dependent intermediate features, PhyLiteAdapt constructs a fixed common representation $\phi(x)$ directly from wireless physical measurements. Historical training information is retained through sufficient statistics, which are incrementally updated as new data arrive. By fitting a parameterized shared adaptation target, PhyLiteAdapt obtains an analytically optimized readout shared across all subnetworks, without historical training-data replay or backpropagation. The affine structure of the optimal readout allows its two basis readouts to be obtained before selecting the residualization coefficient.

\subsubsection{Task-Aware Fusion}

Although the shared adaptation branch captures common adaptation knowledge, its effectiveness depends on both subnetwork prediction heterogeneity and the native task metric. PhyLiteAdapt derives an analytical reference for the residualization coefficient by characterizing the family-mean squared prediction risk under target-matched fusion. For each residualization candidate, the contributions of the shared adaptation output and pretrained predictions are calibrated for individual subnetworks using native task metrics. The final residualization and fusion coefficients are then selected by family-wide validation performance.

At each adaptation stage, PhyLiteAdapt first obtains the basis readouts through incremental analytic fitting. Validation data are then used to construct residualization candidates, calibrate the fusion coefficients for each candidate, and select the final adaptation configuration. This process preserves the original elastic network structure while enabling computationally efficient continual adaptation.

\subsection{Physical Measurement Representation}
\label{subsec:physical_representation}

The intermediate features of elastic subnetworks may vary with their elastic configurations, making it challenging to establish a common feature space for shared analytic adaptation. In contrast, wireless physical measurements are independent of subnetwork configurations and provide task-relevant information shared across the entire elastic network. Motivated by this observation, PhyLiteAdapt constructs a fixed representation directly from wireless physical measurements, establishing a common feature space for shared analytic adaptation independently of the pretrained elastic backbone.

For each wireless task $\tau$, we construct a deterministic mapping $h_\tau:\mathcal{X}_\tau\rightarrow\mathbb{R}^{d_\tau}$ to extract physical features $h_\tau(x)$ from the input sample $x$, characterizing task-specific physical measurements. Unlike intermediate NN activations, these extracted features are inherently independent of subnetwork width and depth.

To maintain a consistent representation across adaptation stages, the extracted features are standardized using statistics obtained from the initial training data:
\begin{equation}\label{eq:feature_standardization}
    z(x)=
    \frac{h_\tau(x)-\mu_\tau}
    {\max(\sigma_\tau,\epsilon)},
\end{equation}
where $\mu_\tau$ and $\sigma_\tau$ are the element-wise mean and standard deviation, respectively, $\epsilon>0$ ensures numerical stability, and the maximum and division apply element-wise.

We further introduce a fixed nonlinear mapping to construct the physical measurement representation:
\begin{equation}\label{eq:physical_mapping}
    \phi(x)=
    \begin{bmatrix}
        z(x)^\top,\,
        \gamma_\phi\,\mathrm{SiLU}(\gamma_R R^\top z(x)+b)^\top,\,
        1
    \end{bmatrix}^\top
    \in\mathbb{R}^D,
\end{equation}
where $R\in\mathbb{R}^{d_\tau\times m}$ is a fixed random projection matrix, $b\in\mathbb{R}^m$ is a fixed bias vector, $\gamma_R$ and $\gamma_\phi$ control the projection and feature scales, respectively, and $D=d_\tau+m+1$. Inspired by RanPAC~\cite{mcdonnell2023ranpac}, we couple random projections with nonlinear activation to capture interactions among physical features and enrich representational capacity without introducing trainable feature-extraction parameters. The function $\mathrm{SiLU}(\cdot)$ denotes the element-wise sigmoid linear unit~\cite{elfwing2018silu}.

The resulting fixed representation provides a common feature space for accumulating historical training information and learning shared adaptation knowledge across elastic subnetworks. However, a common feature space does not imply identical pretrained predictions or adaptation requirements. The next subsection thus develops a parameterized shared adaptation mechanism to handle such differences.

\subsection{Shared Incremental Analytic Adaptation}
\label{subsec:shared_adaptation}

The physical representation established in Section~III-C provides a common feature space for all elastic subnetworks. In this section, we first formulate a parameterized shared adaptation objective and derive a closed-form update rule based on incrementally accumulated sufficient statistics. We then characterize the optimality and cost of shared adaptation and derive an analytical reference for residualization selection that accounts for subnetwork prediction heterogeneity.

\subsubsection{Shared Adaptation Objective}

Although the physical representation enables all elastic subnetworks to share a common feature space, their adaptation requirements may differ due to heterogeneous pretrained predictions. To learn a shared readout that accommodates the entire subnetwork family, we define the mean pretrained prediction as
\begin{equation}\label{eq:mean_pred}
    \bar{f}^0(x)=\frac{1}{K}\sum_{s\in\mathcal{S}}f_s^0(x).
\end{equation}

The shared adaptation target is then formulated as
\begin{equation}\label{eq:shared_target}
    u_\rho(x,y)=y-\rho\bar{f}^0(x),\quad\rho\in[0,1],
\end{equation}
where $\rho=0$ corresponds to direct target fitting and $\rho=1$ corresponds to shared residual fitting. For $0<\rho<1$, the target interpolates between the two endpoints as $u_\rho=(1-\rho)y+\rho(y-\bar{f}^0(x))$. Section~III-D3 shows why the mean pretrained prediction is the appropriate reference for a shared readout.

To incorporate information from sequentially arriving wireless data, let $\mathcal{D}_j^{\mathrm{tr}}=\{(x_{j,i},y_{j,i})\}_{i=1}^{n_j}$ denote the training samples used from the $j$th data batch. At adaptation stage $t$, given a residualization coefficient $\rho$, the shared readout $W_t^\star(\rho)\in\mathbb{R}^{D\times q}$ is obtained by minimizing the weighted ridge regression objective
\begin{equation}\label{eq:ridge_obj}
\begin{aligned}
    W_t^\star(\rho)
    &=\arg\min_W J_t(W;\rho),\\
    J_t(W;\rho)
    &=\sum_{j=0}^{t}\frac{\pi_{t,j}}{n_j}
    \sum_{i=1}^{n_j}\omega_{j,i}
    \left\|u_\rho(x_{j,i},y_{j,i})
    -W^\top\phi(x_{j,i})\right\|_2^2\\
    &\quad+\lambda\|W\|_F^2,
\end{aligned}
\end{equation}
where $\omega_{j,i}\geq0$ is the task-specific sample weight typically set to $1$, $\lambda>0$ is the regularization coefficient, and $\pi_{t,j}$ controls the contribution of each observed wireless environment. Specifically, the batch weights are defined as
\begin{equation}\label{eq:batch_weights}
    \pi_{t,j}
    =
    \frac{\widetilde{\pi}_{t,j}}
    {\sum_{l=0}^{t}\widetilde{\pi}_{t,l}},
    \quad
    \widetilde{\pi}_{t,j}
    =
    \begin{cases}
        \gamma, & j=0,\\
        \delta^{t-j}, & 1\leq j\leq t,
    \end{cases}
\end{equation}
where $\gamma>0$ controls the emphasis on the initial environment, and $\delta\in(0,1]$ governs the relative weight of prior batches.

\subsubsection{Incremental Analytic Update}

Since both the physical representation and the pretrained subnetwork predictions remain fixed throughout adaptation, the contribution of each data batch to the fitting objective can be retained through sufficient statistics. Specifically, let $\phi_{j,i}=\phi(x_{j,i})$. For the $j$th data batch, we construct three batch-level statistics:
\begin{subequations}\label{eq:batch_statistics}
\begin{align}
    G^{(j)}
    &=\frac{1}{n_j}\sum_{i=1}^{n_j}
    \omega_{j,i}\phi_{j,i}\phi_{j,i}^{\top},\\
    Y^{(j)}
    &=\frac{1}{n_j}\sum_{i=1}^{n_j}
    \omega_{j,i}\phi_{j,i}y_{j,i}^{\top},\\
    A^{(j)}
    &=\frac{1}{n_j}\sum_{i=1}^{n_j}
    \omega_{j,i}\phi_{j,i}\bar{f}^{0}(x_{j,i})^{\top},
\end{align}
\end{subequations}
where $G^{(j)}\in\mathbb{R}^{D\times D}$ captures the second-order statistics of the physical representations, while $Y^{(j)},A^{(j)}\in\mathbb{R}^{D\times q}$ characterize their cross-correlations with the task targets and the mean pretrained predictions, respectively.

At stage $t$, the historical and newly constructed statistics are aggregated using the batch weights defined in~\eqref{eq:batch_weights}:
\begin{equation}\label{eq:aggregated_statistics}
    (G_t,Y_t,A_t)
    =
    \sum_{j=0}^{t}\pi_{t,j}
    \left(G^{(j)},Y^{(j)},A^{(j)}\right).
\end{equation}
Retaining batch-level statistics allows the contribution of previously observed environments to be adjusted without revisiting their training samples.

Using the aggregated statistics, the shared adaptation objective can be equivalently expressed as
\begin{equation}\label{eq:quadratic_objective}
    J_t(W;\rho)
    =
    \operatorname{tr}\left(W^\top H_tW\right)
    -2\operatorname{tr}\left[W^\top(Y_t-\rho A_t)\right]
    +\kappa_{t,\rho},
\end{equation}
where $H_t=G_t+\lambda I_D$, $I_D$ is the $D$-dimensional identity matrix, and $\kappa_{t,\rho}$ is independent of $W$. Since $G_t\succeq0$ and $\lambda>0$, $H_t$ is positive definite and $J_t(W;\rho)$ is strictly convex with respect to $W$. Setting $\nabla_W J_t(W;\rho)=0$ yields the unique global minimizer:
\begin{equation}\label{eq:shared_analytic_solution}
    W_t^\star(\rho)
    =
    (G_t+\lambda I_D)^{-1}(Y_t-\rho A_t).
\end{equation}

Since all $W$-dependent terms in~\eqref{eq:quadratic_objective} are fully determined by the accumulated statistics, incremental analytic adaptation and joint fitting over all observed training samples yield exactly the same normal equations and, by uniqueness, the same optimal readout under identical fitting conditions.

Moreover, since the accumulated statistics are independent of $\rho$, the analytical solution can be equivalently expressed as
\begin{equation}\label{eq:affine_readout}
    W_t^\star(\rho)=W_{t,Y}-\rho W_{t,A},
\end{equation}
where $W_{t,Y}=H_t^{-1}Y_t$ and $W_{t,A}=H_t^{-1}A_t$ are two basis readouts corresponding to fitting the task targets and the mean pretrained predictions, respectively.

Under fixed fitting conditions, both basis readouts can be obtained using a common matrix factorization independently of $\rho$. Consequently, the entire family of optimal shared readouts is characterized by an affine function of $\rho$. This property separates high-dimensional readout learning from low-dimensional residualization selection, allowing different residualization candidates to be evaluated without recomputing sufficient statistics or performing additional readout fitting.

\subsubsection{Analysis of Shared Adaptation}

Consider any fixed $\rho\in[0,1]$ under the same physical representation, training samples, fitting weights, and regularization coefficient for all subnetworks. We suppress $\rho$ in the readout and objective notation when it is held fixed. For each subnetwork $s\in\mathcal{S}$, the independent adaptation objective is defined as
\begin{equation}\label{eq:independent_objective}
\begin{aligned}
    J_{t,s}(W)
    ={}&\sum_{j=0}^{t}\sum_{i=1}^{n_j}\xi_{t,j,i}
    \left\|y_{j,i}-\rho f_s^0(x_{j,i})
    -W^\top\phi_{j,i}\right\|_2^2\\
    &+\lambda\|W\|_F^2,
\end{aligned}
\end{equation}
where $\xi_{t,j,i}=\pi_{t,j}\omega_{j,i}/n_j$. Let $W_{t,s}^\star=\arg\min_W J_{t,s}(W)$ denote the independently optimized readout of subnetwork $s$.

Let $v(x)=K^{-1}\sum_{s\in\mathcal{S}}\|f_s^0(x)-\bar{f}^0(x)\|_2^2$ denote the subnetwork prediction dispersion at $x$. For an arbitrary shared adaptation output $c\in\mathbb{R}^q$, the average squared prediction error across all subnetworks can be decomposed as
\begin{equation}\label{eq:shared_residual_decomposition}
\begin{aligned}
    &\frac{1}{K}\sum_{s\in\mathcal{S}}
    \left\|y-\rho f_s^0(x)-c\right\|_2^2\\
    &\quad=
    \left\|u_\rho(x,y)-c\right\|_2^2
    +\rho^2v(x).
\end{aligned}
\end{equation}
Since the second term is independent of $c$, using $u_\rho$ in place of the individual targets leaves the minimizer unchanged under the common ridge penalty. Thus, the shared readout at $\rho$ is
\begin{equation}\label{eq:shared_family_objective}
    W_t^\star
    =
    \arg\min_W\frac{1}{K}
    \sum_{s\in\mathcal{S}}J_{t,s}(W).
\end{equation}

To quantify the fitting cost of sharing, we define the average excess regularized fitting loss relative to independent adaptation as
\begin{equation}\label{eq:sharing_loss}
    \Delta_t^{\mathrm{share}}(\rho)
    =
    \frac{1}{K}\sum_{s\in\mathcal{S}}
    \left[J_{t,s}(W_t^\star)-J_{t,s}(W_{t,s}^\star)\right].
\end{equation}
The following proposition characterizes the relationship between shared and independent adaptation.

\begin{proposition}[Optimality and Cost of Shared Adaptation]
\label{prop:shared_adaptation}
Under the common fitting conditions specified above, the optimal shared readout at $\rho$ is the arithmetic mean of the independently optimized readouts:
\begin{equation}\label{eq:shared_readout_optimality}
    W_t^\star
    =
    \frac{1}{K}\sum_{s\in\mathcal{S}}W_{t,s}^\star.
\end{equation}
Moreover, the sharing-induced excess fitting loss satisfies
\begin{equation}\label{eq:sharing_loss_exact}
    \Delta_t^{\mathrm{share}}(\rho)
    =
    \frac{1}{K}\sum_{s\in\mathcal{S}}
    \left\|W_{t,s}^\star-W_t^\star\right\|_{H_t}^2,
\end{equation}
where $\|M\|_{H_t}^2=\operatorname{tr}(M^\top H_tM)$ and $H_t=G_t+\lambda I_D$. Let $V_t^{\mathrm{tr}}=\sum_{j=0}^{t}\sum_{i=1}^{n_j}\xi_{t,j,i}v(x_{j,i})$ denote the training-weighted prediction dispersion. Keeping fitting conditions fixed as $\rho$ varies gives
\begin{equation}\label{eq:sharing_loss_bound}
    \Delta_t^{\mathrm{share}}(\rho)
    =
    \rho^2\Delta_t^{\mathrm{share}}(1)
    \leq
    \rho^2V_t^{\mathrm{tr}}.
\end{equation}
\end{proposition}

\begin{proof}
See Appendix~\ref{app:shared_adaptation_proof}.
\end{proof}

Computationally, shared adaptation reduces readout parameter storage from $KDq$ to $Dq$ and avoids constructing subnetwork-specific reference statistics and solving separate readout systems. Proposition~\ref{prop:shared_adaptation} further shows that the sharing-induced excess fitting loss scales quadratically with $\rho$ and vanishes at $\rho=0$. However, eliminating the excess fitting loss induced by sharing does not necessarily minimize the prediction risk, since $\rho$ also determines how pretrained predictions are incorporated into the shared adaptation target. We therefore further investigate the relationship between residualization and prediction performance.


By construction, the shared adaptation target satisfies $y=u_\rho(x,y)+\rho\bar{f}^0(x)$. Since the shared adaptation output $c_{t,\rho}(x)=W_t^\star(\rho)^\top\phi(x)$ approximates $u_\rho(x,y)$, a natural way to recover the task target is to combine the shared adaptation output with the scaled mean pretrained prediction. During elastic inference, however, only the prediction of the active subnetwork is available. Replacing $\bar{f}^0(x)$ with $f_s^0(x)$ yields the reference prediction $c_{t,\rho}(x)+\rho f_s^0(x)$, corresponding to $(\alpha_{t,s},\beta_{t,s})=(1,\rho)$ in~\eqref{eq:adapted_prediction}. We refer to this configuration as target-matched (TM) fusion.
Under this reference, the prediction of subnetwork $s$ is given by $\rho f_s^0(x)+c_{t,\rho}(x)$, where $c_{t,\rho}(x)=W_t^\star(\rho)^\top\phi(x)$ denotes the shared adaptation output.

Let $\mathbb{E}_t$ denote an evaluation average common to all subnetworks, and define $V_t^{\mathrm{eval}}=\mathbb{E}_t[v(x)]$. Following~\eqref{eq:shared_residual_decomposition}, the family-mean squared prediction risk under TM fusion is
\begin{equation}\label{eq:tm_squared_risk}
    \mathcal{L}_t^{\mathrm{TM}}(\rho)
    =
    \mathbb{E}_t\|u_\rho(x,y)-c_{t,\rho}(x)\|_2^2
    +\rho^2V_t^{\mathrm{eval}}.
\end{equation}

According to~\eqref{eq:affine_readout}, both basis readouts are obtained independently of $\rho$. Let $e_Y=W_{t,Y}^\top\phi(x)-y$ and $e_A=W_{t,A}^\top\phi(x)-\bar{f}^0(x)$ denote the corresponding fitting errors. Substituting the affine readout into~\eqref{eq:tm_squared_risk} yields a quadratic function of $\rho$:
\begin{equation}\label{eq:rho_quadratic_risk}
    \mathcal{L}_t^{\mathrm{TM}}(\rho)
    =
    \mathbb{E}_t\|e_Y-\rho e_A\|_2^2
    +\rho^2V_t^{\mathrm{eval}}.
\end{equation}
When $\mathbb{E}_t\|e_A\|_2^2+V_t^{\mathrm{eval}}>0$, minimizing the quadratic risk yields
\begin{equation}\label{eq:rho_sq_opt}
    \rho_{t,\mathrm{sq}}^\star
    =
    \operatorname{clip}_{[0,1]}\!\left(
        \frac{\mathbb{E}_t[e_Y^\top e_A]}
        {\mathbb{E}_t\|e_A\|_2^2+V_t^{\mathrm{eval}}}
    \right),
\end{equation}
where $\operatorname{clip}_{[0,1]}(\cdot)$ denotes projection onto $[0,1]$. If the denominator is zero, all $\rho\in[0,1]$ attain the same squared risk.

This result reveals how the optimal degree of residualization balances shared target fitting against subnetwork prediction heterogeneity. Specifically, greater prediction heterogeneity favors a smaller $\rho$ when other fitting-error moments are fixed.

In practice, we estimate the moments in~\eqref{eq:rho_sq_opt} using validation samples from the observed environments, yielding an empirical analytical reference $\hat{\rho}_{t,\mathrm{sq}}^\star$. Since this reference is derived under squared prediction risk and TM fusion, it does not necessarily minimize the native task risk after fusion calibration. We therefore construct a compact residualization candidate set
\begin{equation}\label{eq:rho_search_set}
    \mathcal{P}_t=
    \left\{0,\hat{\rho}_{t,\mathrm{sq}}^\star,1\right\},
\end{equation}
which covers direct target fitting, analytically guided residualization, and shared residual fitting. The final residualization coefficient is selected after calibrating the fusion coefficients for each candidate according to native task metrics, as described in Section~III-E.

\subsection{Task-Aware Fusion}
\label{subsec:calibration}

\subsubsection{Target-Matched Fusion Reference}

Although TM fusion provides an analytical reference for residualization selection, its coefficients are not necessarily optimal for individual subnetworks or native task metrics. Let $\varepsilon_{t,\rho}(x,y)=c_{t,\rho}(x)-u_\rho(x,y)$ denote the fitting error of the shared adaptation output. Under TM fusion, the prediction error of subnetwork $s$ can be expressed as
\begin{equation}\label{eq:tm_error_decomp}
    \rho f_s^0(x)+c_{t,\rho}(x)-y
    =
    \varepsilon_{t,\rho}(x,y)
    +\rho\bigl(f_s^0(x)-\bar{f}^0(x)\bigr).
\end{equation}

Although the cross term in the squared error vanishes when averaged over subnetworks, it can contribute differently to individual subnetwork prediction errors. Furthermore, the quadratic fitting objective and native task metrics may not be aligned, particularly for tasks involving nonlinear evaluation losses or discrete decisions. These observations motivate calibrating the fusion coefficients according to native task metrics, rather than directly adopting the TM reference, to accommodate heterogeneous prediction behaviors while retaining a common adaptation branch.

\subsubsection{Native-Risk-Based Calibration}

Following the seen-domain risk defined in Section~III-A, we calibrate the fusion coefficients using validation samples from all observed environments. Specifically, let $\mathcal{D}_j^{\mathrm{dev}}=\{(x_{j,i},y_{j,i})\}_{i=1}^{n_j^{\mathrm{dev}}}$ denote the validation set of batch $j$. For a given residualization coefficient $\rho$, the empirical risk of subnetwork $s$ under fusion coefficients $(\alpha,\beta)$ is defined as
\begin{equation}\label{eq:cal_native_risk}
\begin{aligned}
    &\widehat{R}_{t,s}^{\mathrm{dev}}(\alpha,\beta;\rho)\\
    &\quad=\frac{1}{t+1}\sum_{j=0}^{t}
    \frac{1}{n_j^{\mathrm{dev}}}
    \sum_{i=1}^{n_j^{\mathrm{dev}}}
    \ell_\tau\!\left(
        \beta f_s^0(x_{j,i})
        +\alpha c_{t,\rho}(x_{j,i}),
        y_{j,i}\right).
\end{aligned}
\end{equation}

For each task $\tau$, let $\mathcal{B}_\tau\subset\mathbb{R}^2$ denote the task-dependent feasible set of fusion coefficients, which includes $(0,1)$ corresponding to the original pretrained prediction. For a fixed $\rho$, the fusion coefficients are obtained by minimizing the native empirical risk:
\begin{equation}\label{eq:cal_selection}
    \bigl(\alpha_{t,s}^\star(\rho),\beta_{t,s}^\star(\rho)\bigr)
    \in
    \arg\min_{(\alpha,\beta)\in\mathcal{B}_\tau}
    \widehat{R}_{t,s}^{\mathrm{dev}}(\alpha,\beta;\rho).
\end{equation}

The optimization is performed according to the structure of the native task loss. For regression tasks with squared-error objectives, the empirical risk is a convex quadratic function of $(\alpha,\beta)$ and can be minimized through bounded least squares. Other convex regression losses can be handled using bounded convex optimization over convex feasible sets. For tasks involving an $\arg\max$ decision over the fused prediction scores, the decision is invariant to positive scaling. Thus, when $\beta>0$, the fusion coefficients can be parameterized by a single effective gain $g=\alpha/\beta$ with $\beta=1$, allowing a one-dimensional search over a discrete feasible gain set. This parameterization preserves the pretrained prediction at $g=0$.

Under TM fusion, the effective gain is $g=1/\rho$ for $\rho>0$, while the limiting case $\rho=0$ corresponds to using the shared adaptation output alone. Native-risk-based calibration allows the fusion coefficients to depart from this reference according to the task metric.

Since $(0,1)\in\mathcal{B}_\tau$, the optimal calibrated prediction satisfies
\begin{equation}\label{eq:cal_non_degradation}
    \widehat{R}_{t,s}^{\mathrm{dev}}
    \bigl(\alpha_{t,s}^\star(\rho),\beta_{t,s}^\star(\rho);\rho\bigr)
    \leq
    \widehat{R}_{t,s}^{\mathrm{dev}}(0,1;\rho),
\end{equation}
ensuring that calibration does not increase the empirical risk relative to the pretrained prediction on the validation set.

For each $\rho\in\mathcal{P}_t$, the corresponding optimal shared readout is directly constructed using~\eqref{eq:affine_readout}, and the fusion coefficients are calibrated according to~\eqref{eq:cal_selection}. Let
\begin{equation}\label{eq:calibrated_risk}
    \widehat{R}_{t,s}^{\mathrm{cal}}(\rho)
    =
    \widehat{R}_{t,s}^{\mathrm{dev}}
    \bigl(\alpha_{t,s}^\star(\rho),\beta_{t,s}^\star(\rho);\rho\bigr)
\end{equation}
denote the resulting empirical risk after calibration. For a fixed $\rho$, the empirical family-mean risk is separable with respect to the subnetwork-specific fusion coefficients. Therefore, independently minimizing each subnetwork's empirical risk also minimizes the empirical family-mean risk over the Cartesian product $\prod_{s\in\mathcal{S}}\mathcal{B}_\tau$, avoiding a combinatorial search over the fusion coefficients of all subnetworks.

Following the family-mean task risk defined in~\eqref{eq:family_risk}, the final residualization coefficient is selected as
\begin{equation}\label{eq:rho_final_selection}
    \rho_t^\star
    \in
    \arg\min_{\rho\in\mathcal{P}_t}
    \frac{1}{K}\sum_{s\in\mathcal{S}}
    \widehat{R}_{t,s}^{\mathrm{cal}}(\rho).
\end{equation}

This two-stage selection strategy combines the analytical characterization of shared adaptation with native-risk-based calibration, \textcolor{black}{reducing the residualization search space and avoiding repeated high-dimensional readout fitting across residualization candidates under fixed fitting conditions.} The final adapted predictors in~\eqref{eq:adapted_prediction} are constructed using $W_t^\star(\rho_t^\star)$ and the corresponding fusion coefficients $\alpha_{t,s}^\star(\rho_t^\star)$ and $\beta_{t,s}^\star(\rho_t^\star)$. The calibration introduces at most $2K$ scalar coefficients while retaining a common readout across the entire subnetwork family. In implementation, the regularization coefficient $\lambda$ is selected from a finite candidate set using the same validation criterion, with the residualization candidates constructed separately for each $\lambda$.

Together, these components provide a computationally efficient adaptation strategy for the problem formulated in~\eqref{eq:adapt_problem}. The physical measurement representation establishes a common adaptation space independent of subnetwork configurations, while shared incremental analytic adaptation incorporates newly arriving data without historical training-data replay or backpropagation. For tasks with high-dimensional outputs, the shared readout can be compressed for efficient deployment. Task-aware fusion further accommodates heterogeneous prediction behaviors and native task metrics across the subnetwork family while preserving the original elastic backbone.

\section{Experimental Evaluation}

\subsection{Experimental Settings}

We evaluate PhyLiteAdapt on three RAN tasks: wireless localization, beam selection, and OFDM channel estimation. For each task, the elastic backbone is pretrained on batch $\mathcal{D}_0$ (B0) and continually adapted to four sequential batches $\mathcal{D}_1,\ldots,\mathcal{D}_4$ (B1$,\ldots,$B4) under wireless distribution shifts.

\subsubsection{Tasks and Datasets}

\begin{figure*}[t]
    \centering
    \includegraphics[width=\linewidth]{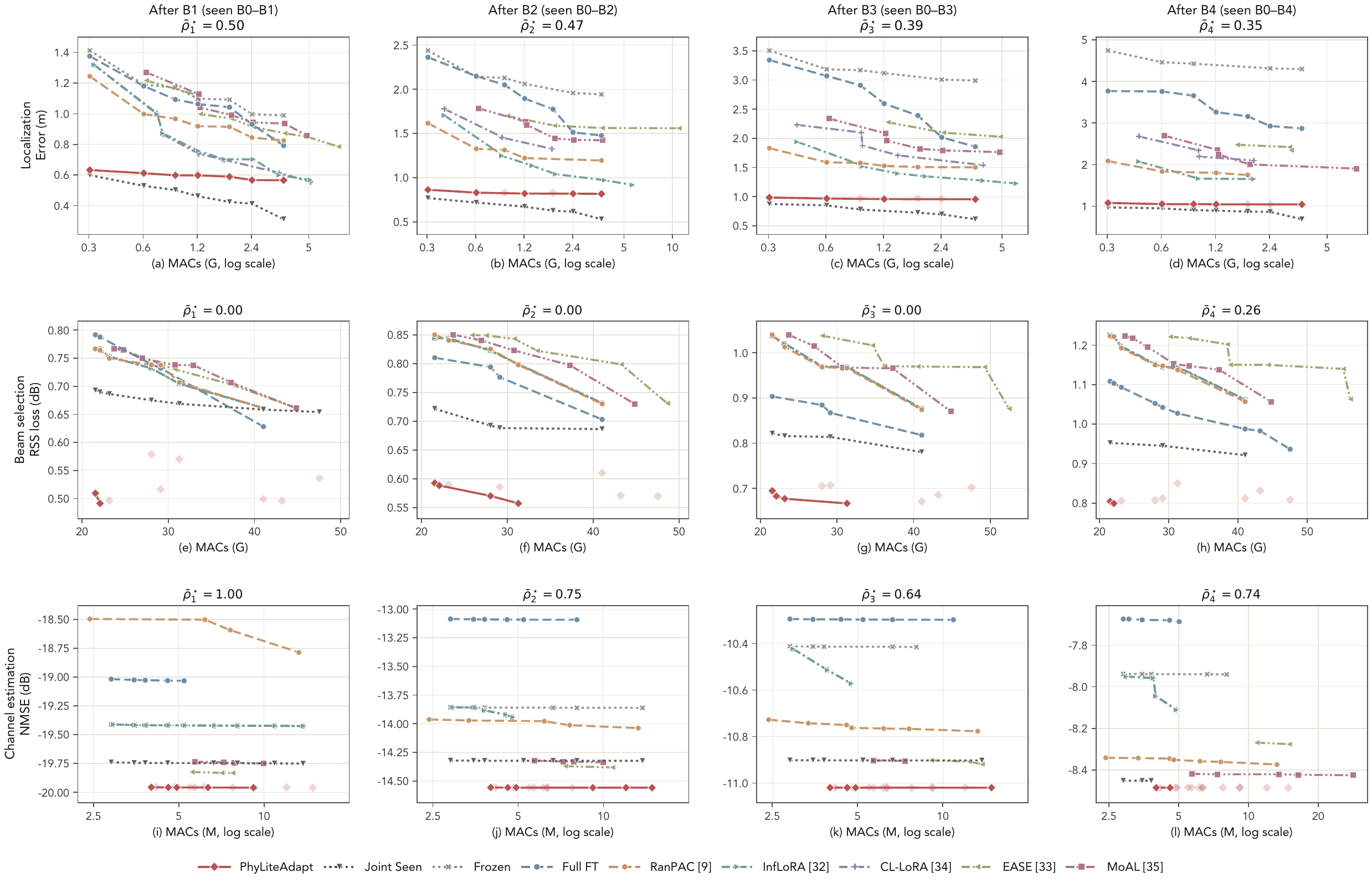}
    \caption{Performance--computation Pareto fronts across successive adaptation stages for three RAN tasks.}
    \label{fig:elastic_inference}
\end{figure*}
\begin{figure*}[t]
    \centering
    \includegraphics[width=\linewidth]{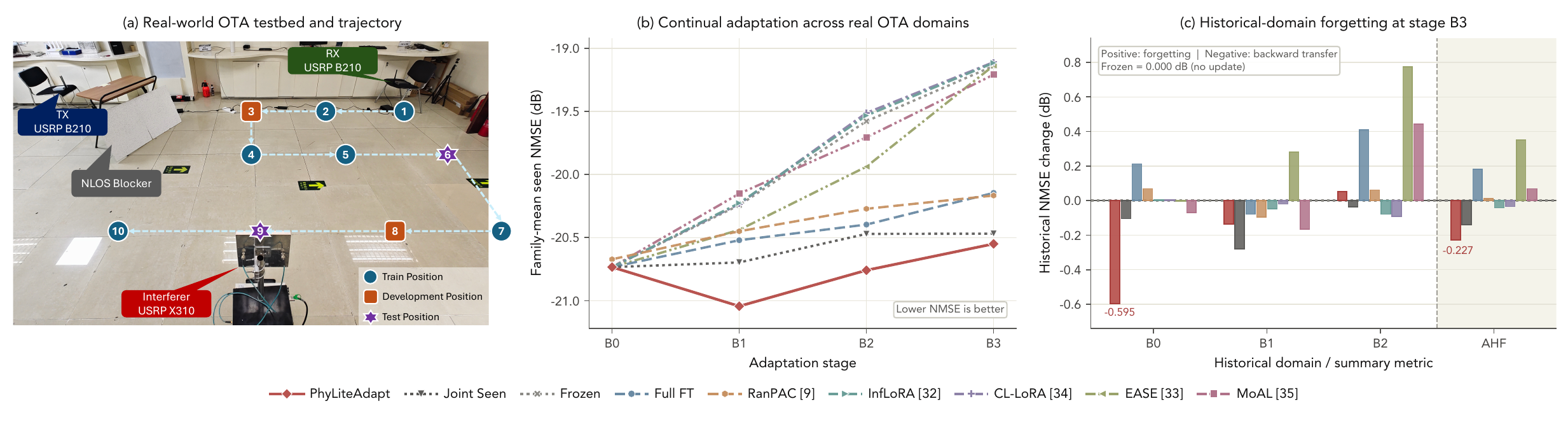}
    \caption{Real-world over-the-air (OTA) evaluation for OFDM channel estimation: (a) indoor three-USRP testbed and receiver trajectory, (b) family-mean seen-domain NMSE across continual adaptation stages, and (c) historical-domain NMSE change and average historical forgetting (AHF) at stage B3.}
    \label{fig:ota}
\end{figure*}

\textit{(i) Wireless localization:} On the measured $1.272$-GHz industrial indoor DICHASUS-cf02 dataset~\cite{euchner2022dichasus_cf0x}, 2D positions are predicted from CSI across 32 distributed antennas and 32 uniformly selected subcarriers, with five spatial domains partitioned along the $X$-coordinate at $-7$, $-5$, $-3$, and $-1$~m. We construct an elastic WiFo~\cite{liu2025wifo} backbone via StruJEPA~\cite{ding2026strujepa} with $K=9$ subnetworks. The physical features ($d_\tau=161$) comprise pooled amplitude, real and imaginary parts of RMS-normalized CSI, and log-RMS amplitude. We report the mean Euclidean positioning error.

\textit{(ii) Beam selection:} On the $28$-GHz indoor BeamFormer ray-tracing dataset~\cite{feng2025beamformer_dataset} with a $16\times16$ transmit antenna array, the optimal beam among 1600 candidates is predicted from received signal strength (RSS) measurements of 64 fixed probing beams, with five domains partitioned by transmitter--receiver distance at 3, 6, 9, and 12~m. We construct an elastic BeamFormer~\cite{feng2026beamformer} backbone via StruJEPA with $K=9$ subnetworks. The physical features ($d_\tau=64$) consist of the square roots of normalized RSS measurements. We report the RSS loss relative to the optimal beam.

\textit{(iii) OFDM channel estimation:} We generate SISO channels using the 3GPP TDL-A model over a $120\times14$ time--frequency grid with $15$-kHz subcarrier spacing. The training and validation data cover SNRs of 0--25~dB and delay spreads of 25--300~ns. Five domains correspond to maximum Doppler frequencies of 200, 400, 600, 800, and 1000~Hz. We construct an A-MMSE~\cite{ha2025ammse} elastic backbone via StruJEPA with $K=15$ subnetworks. The physical features ($d_\tau=162$) comprise the real and imaginary parts of 80 pilot-based LS estimates, their log-RMS amplitude, and the estimated noise variance. We report the normalized mean squared error (NMSE).

\subsubsection{Baselines and Implementation Details}

All methods start from identical pretrained weights. Gradient-based baselines include full fine-tuning (Full FT), wireless-task adaptations of InfLoRA~\cite{liang2024inflora}, EASE~\cite{zhou2024ease}, CL-LoRA~\cite{he2025cllora}, and MoAL~\cite{gao2025moal}, as well as joint training on all seen data (Joint Seen) as a reference with historical training data access. All gradient-based methods adopt sandwich training with the largest, smallest, and one randomly sampled intermediate subnetwork per minibatch. Gradient-free baselines comprise the frozen backbone (Frozen) and analytic RanPAC~\cite{mcdonnell2023ranpac}. The validation cache retains at most 256 samples per observed domain for fusion calibration and model selection. PhyLiteAdapt uses fixed Gaussian random projections with SiLU activation ($m=512$, $\gamma=4$, $\delta=1$). \textcolor{black}{For OFDM channel estimation, the deployed shared readout is compressed via rank-$256$ truncated SVD followed by fusion recalibration.} All reported \textcolor{black}{PhyLiteAdapt} results are averaged over three independent runs with different random seeds. Experiments run on NVIDIA RTX 4090 GPUs with CUDA 12.4.

\subsection{Experimental Results}

\begin{figure*}[t]
    \centering
    \includegraphics[width=\linewidth]{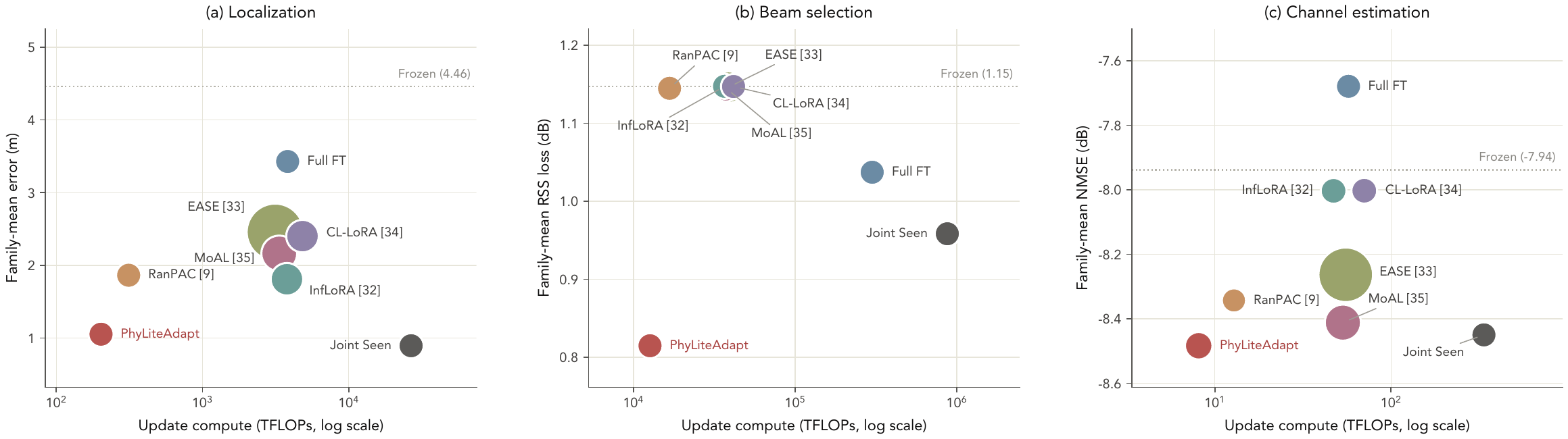}
    \caption{Update-computation--performance tradeoff across three RAN tasks, with bubble size indicating relative inference MACs.}
    \label{fig:update_tradeoff}
\end{figure*}

\subsubsection{Elastic Inference Performance Across Adaptation Stages}

Fig.~\ref{fig:elastic_inference} presents the performance--computation Pareto fronts of different adaptation methods across four successive data-arrival stages for wireless localization, beam selection, and channel estimation.

As new data arrive, PhyLiteAdapt consistently maintains favorable Pareto fronts across all three tasks. After B4, the two-stage strategy selects \textcolor{black}{three-seed averages of $\bar{\rho}_4^\star=0.353$, $0.256$, and $0.738$} for localization, beam selection, and channel estimation, respectively, as analyzed in Section~IV-B5. PhyLiteAdapt achieves a family-mean localization error of \textcolor{black}{$1.054$}~m, outperforming $1.810$~m for InfLoRA and $3.429$~m for Full FT while approaching $0.895$~m for Joint Seen. Furthermore, it surpasses all baselines across the other two tasks. It yields \textcolor{black}{$0.815$}~dB RSS loss in beam selection compared to $0.958$~dB for Joint Seen and $1.037$~dB for Full FT, and achieves \textcolor{black}{$-8.484$}~dB NMSE in channel estimation compared to $-8.450$~dB for Joint Seen and $-7.679$~dB for Full FT. Across computational budgets, PhyLiteAdapt markedly improves low-cost subnetworks. By combining a subnetwork-independent physical representation and shared analytic adaptation with task-aware fusion, PhyLiteAdapt sustains continual adaptation across the entire elastic subnetwork family rather than only high-budget configurations.

\subsubsection{Real-World Over-the-Air Evaluation}

To validate practical applicability and historical knowledge retention under \textcolor{black}{real-world wireless distribution shifts}, we further evaluate PhyLiteAdapt on an indoor over-the-air (OTA) OFDM channel estimation testbed. As shown in Fig.~\ref{fig:ota}(a), the setup comprises a USRP B210 transmitter behind an NLOS blocker, a USRP X310 interferer, and a mobile USRP B210 receiver \textcolor{black}{collecting measurements at 10 spatial positions over six n78 carrier frequencies of 3.32--3.56 GHz.} Using the same 15-subnetwork elastic A-MMSE backbone, all methods are pretrained in a clean background-noise environment (B0) and continually adapted to three sequential structured-interference domains: time--frequency chirp (B1), frequency-selective (B2), and time-selective burst interference (B3).

Fig.~\ref{fig:ota}(b) shows the family-mean seen-domain NMSE across stages B0--B3. While the frozen backbone degrades from $-20.73$ to $-19.14$~dB under evolving interference, PhyLiteAdapt \textcolor{black}{maintains the best family-mean NMSE throughout B1--B3}, achieving $-20.55$~dB after B3 compared with $-20.17$~dB for RanPAC, $-20.15$~dB for Full FT, and $-20.47$~dB for Joint Seen. To directly assess historical knowledge retention, Fig.~\ref{fig:ota}(c) reports \textcolor{black}{the historical-domain NMSE change and its average historical forgetting (AHF).} Whereas Full FT and EASE suffer noticeable forgetting , PhyLiteAdapt attains an AHF of $-0.227$~dB, indicating net backward transfer with at most $+0.051$~dB degradation on any historical domain. \textcolor{black}{These results demonstrate the applicability of PhyLiteAdapt to real-world interference-induced distribution shifts while effectively preserving historical knowledge across elastic subnetworks.}

\subsubsection{Update Cost--Performance Tradeoff}

Fig.~\ref{fig:update_tradeoff} compares the cumulative update computation and family-mean task performance across the three RAN tasks, with bubble size indicating relative inference MACs. PhyLiteAdapt achieves the lowest update computation among all adaptation methods, requiring only 202.35, \textcolor{black}{12,653.02}, and 8.10 TFLOPs for localization, beam selection, and channel estimation, respectively.

Compared with RanPAC, PhyLiteAdapt reduces cumulative update computation by approximately 35.3\%, 24.3\%, and 36.9\% across the three tasks, respectively. Although PhyLiteAdapt requires a single forward sweep over the frozen subnetwork family to obtain the pretrained predictions needed for sufficient-statistic construction, the remaining operations, including physical representation construction, statistical accumulation, shared analytic readout learning, and task-aware fusion, incur only modest additional computation. This efficiency stems from eliminating backbone backpropagation and sharing analytic adaptation across subnetworks. The affine readout structure further avoids redundant linear solves during residualization selection. Moreover, the shared adaptation branch introduces limited inference overhead \textcolor{black}{ with family-mean relative inference MACs of $1.0001\times$, $1.0000\times$, and $1.189\times$ for localization, beam selection, and rank-$256$ channel estimation, respectively}.

\subsubsection{Analysis of Shared Adaptation}

\begin{table*}[t]
    \centering
    \caption{Comparison of Shared and Independent Analytic Adaptation Across Three RAN Tasks Under Selected $\rho_t^\star$}
    \label{tab:shared_vs_independent}
    \footnotesize
    \setlength{\tabcolsep}{4pt}
    \renewcommand{\arraystretch}{1.2}
    \begin{tabular}{lllccccccc}
        \toprule
        \textbf{Task}
        & \textbf{Readout}
        & \textbf{Fusion}
        & \shortstack{\textbf{Family}\\\textbf{Mean} $\downarrow$}
        & \shortstack{\textbf{Full}\\\textbf{Subnet} $\downarrow$}
        & \shortstack{\textbf{Smallest}\\\textbf{Subnet} $\downarrow$}
        & $\boldsymbol{\Delta_t^{\mathrm{share}}(\rho_t^\star)}$
        & \shortstack{$\boldsymbol{(\rho_t^\star)^2 V_t^{\mathrm{tr}}}$\\\textbf{(Ratio)}}
        & \shortstack{\textbf{Mean-Readout}\\\textbf{Rel. Error}}
        & \shortstack{\textbf{Storage}\\\textbf{(FP32)}} \\
        \midrule

        \multirow{4}{*}{\shortstack[l]{
            Localization (m)\\
            $K=9$, $D=674$\\
            \textcolor{black}{$\bar{\rho}_t^\star=0.353$}}}
        & \multirow{2}{*}{Independent}
        & TM
        & \textcolor{black}{1.0510} & \textcolor{black}{1.0442} & \textcolor{black}{1.0597}
        & \multirow{2}{*}{--}
        & \multirow{2}{*}{--}
        & \multirow{2}{*}{--}
        & \multirow{2}{*}{\textcolor{black}{47.39 KiB}} \\
        & & Cal.
        & \textcolor{black}{1.0503} & \textcolor{black}{1.0433} & \textcolor{black}{1.0593}
        & & & & \\

        \cmidrule(lr){2-10}

        & \multirow{2}{*}{Shared}
        & TM
        & \textcolor{black}{1.0567} & \textcolor{black}{1.0469} & \textcolor{black}{1.0930}
        & \multirow{2}{*}{\textcolor{black}{0.01341}}
        & \multirow{2}{*}{\textcolor{black}{0.02421 (55.4\%)}}
        & \multirow{2}{*}{\textcolor{black}{$7.67\times10^{-13}$}}
        & \multirow{2}{*}{\textcolor{black}{5.27 KiB}} \\
        & & Cal.
        & \textcolor{black}{1.0537} & \textcolor{black}{1.0438} & \textcolor{black}{1.0802}
        & & & & \\

        \midrule

        \multirow{4}{*}{\shortstack[l]{
            Beam Selection (dB)\\
            $K=9$, $D=577$\\
            \textcolor{black}{$\bar{\rho}_t^\star=0.256$}}}
        & \multirow{2}{*}{Independent}
        & TM
        & \textcolor{black}{1.0246} & \textcolor{black}{1.0112} & \textcolor{black}{1.0492}
        & \multirow{2}{*}{--}
        & \multirow{2}{*}{--}
        & \multirow{2}{*}{--}
        & \multirow{2}{*}{31.70 MiB} \\
        & & Cal.
        & \textcolor{black}{0.8225} & \textcolor{black}{0.8108} & \textcolor{black}{0.8107}
        & & & & \\

        \cmidrule(lr){2-10}

        & \multirow{2}{*}{Shared}
        & TM
        & \textcolor{black}{1.0253} & \textcolor{black}{1.0120} & \textcolor{black}{1.0491}
        & \multirow{2}{*}{\textcolor{black}{0.00124}}
        & \multirow{2}{*}{\textcolor{black}{0.01967 (6.3\%)}}
        & \multirow{2}{*}{\textcolor{black}{$1.06\times10^{-14}$}}
        & \multirow{2}{*}{3.52 MiB} \\
        & & Cal.
        & \textcolor{black}{0.8146} & \textcolor{black}{0.8089} & \textcolor{black}{0.8045}
        & & & & \\

        \midrule

        \multirow{4}{*}{\shortstack[l]{
            Channel estimation (dB)\\
            $K=15$, $D=675$ \\
            \textcolor{black}{$\bar{\rho}_t^\star=0.738$}}}
        & \multirow{2}{*}{Independent}
        & TM
        & \textcolor{black}{$-8.4743$} & \textcolor{black}{$-8.4744$} & \textcolor{black}{$-8.4743$}
        & \multirow{2}{*}{--}
        & \multirow{2}{*}{--}
        & \multirow{2}{*}{--}
        & \multirow{2}{*}{59.11 MiB} \\
        & & Cal.
        & \textcolor{black}{$-8.4840$} & \textcolor{black}{$-8.4842$} & \textcolor{black}{$-8.4841$}
        & & & & \\

        \cmidrule(lr){2-10}

        & \multirow{2}{*}{Shared}
        & TM
        & \textcolor{black}{$-8.4741$} & \textcolor{black}{$-8.4743$} & \textcolor{black}{$-8.4742$}
        & \multirow{2}{*}{\textcolor{black}{0.00795}}
        & \multirow{2}{*}{\textcolor{black}{0.01959 (40.6\%)}}
        & \multirow{2}{*}{\textcolor{black}{$9.69\times10^{-14}$}}
        & \multirow{2}{*}{3.94 MiB} \\
        & & Cal.
        & \textcolor{black}{$-8.4839$} & \textcolor{black}{$-8.4840$} & \textcolor{black}{$-8.4840$}
        & & & & \\

        \bottomrule
    \end{tabular}

    \vspace{2pt}
    \begin{minipage}{\textwidth}
        \footnotesize
        TM: target-matched fusion;
        Cal: task-aware calibration.
        Ratio denotes the sharing-induced fitting loss divided
        by its theoretical upper bound. 
    \end{minipage}
\end{table*}

Table~\ref{tab:shared_vs_independent} compares shared and independent analytic adaptation under TM fusion and task-aware calibration at the selected $\rho_4^\star$. The relative discrepancies between the shared readout and the arithmetic mean of independently optimized readouts are below $1\times10^{-12}$ across all three tasks, numerically confirming Proposition~\ref{prop:shared_adaptation}. The sharing-induced excess fitting losses account for \textcolor{black}{55.4\%} and \textcolor{black}{40.6\%} of their theoretical upper bounds for localization and channel estimation, respectively. For beam selection, \textcolor{black}{two of three seeds select $\rho_4^\star=0$, where direct target fitting makes the adaptation objective independent of subnetwork predictions, while the remaining seed selects $\hat{\rho}_{4,\mathrm{sq}}^\star=0.768$ with a ratio of 6.3\%. Evaluated across all three seeds at the nonzero analytical squared-risk reference $\bar{\hat{\rho}}_{4,\mathrm{sq}}^\star=0.768$, the corresponding ratio is also only 6.3\%.} These results demonstrate that shared analytic adaptation incurs bounded excess fitting loss while preserving the optimality of the shared readout under common quadratic fitting conditions. After task-aware calibration, sharing increases the family-mean localization error and channel estimation NMSE by only 0.0034~m and \textcolor{black}{less than 0.0002~dB}, respectively, \textcolor{black}{while reducing the family-mean beam selection RSS loss by 0.0078~dB (0.8146 vs.\ 0.8225~dB)}. Although the smallest localization subnetwork exhibits a larger performance gap of approximately \textcolor{black}{0.021~m}, the readout storage is reduced by factors of 9, 9, and 15 across the three tasks. Overall, shared analytic adaptation substantially reduces readout storage while maintaining comparable family-mean task performance to independent adaptation.

\subsubsection{Analysis of Residualization Selection}

\begin{figure*}[t]
    \centering
    \includegraphics[width=\linewidth]{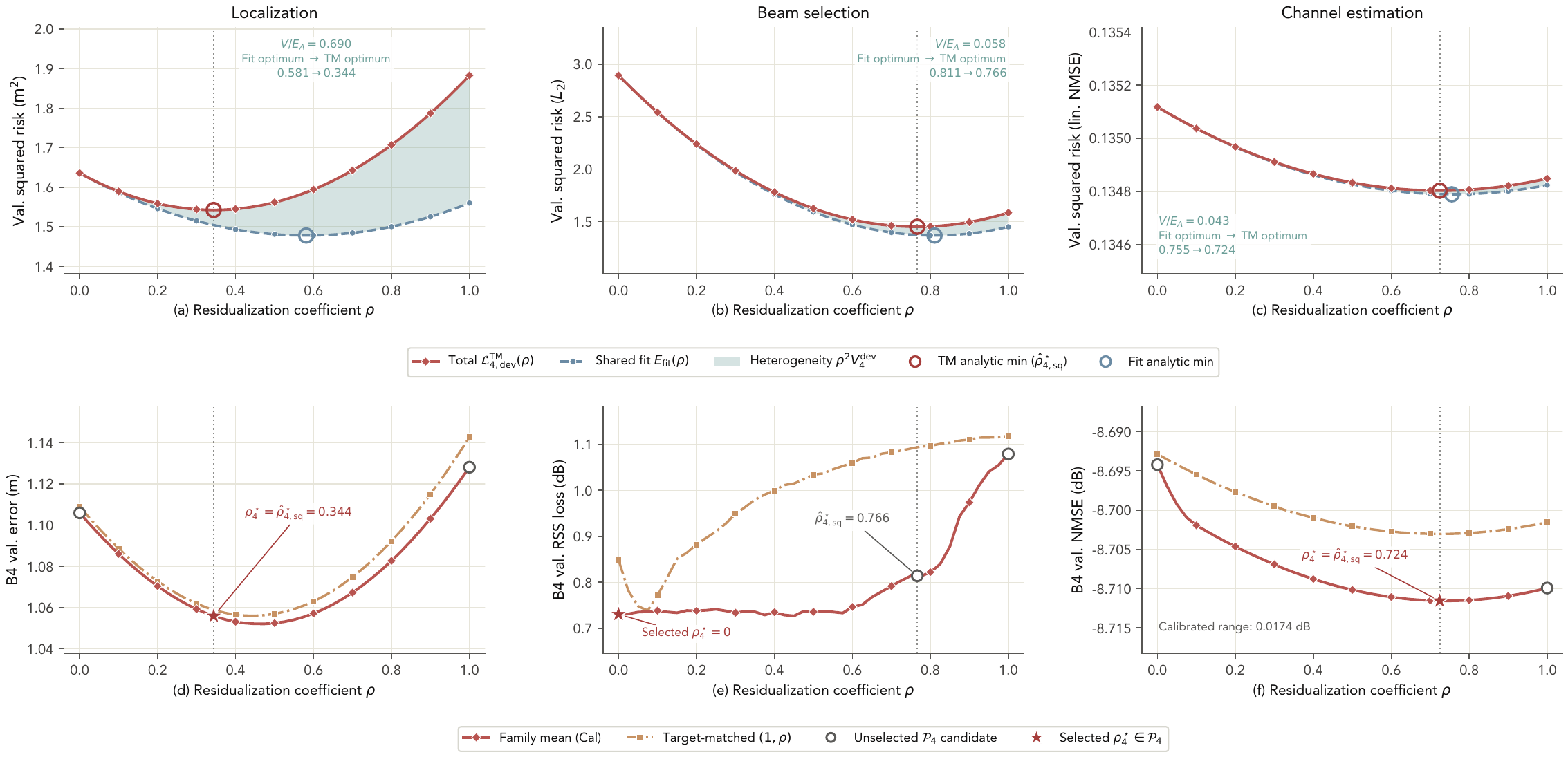}
    \caption{Two-stage residualization selection across three RAN tasks: (a)--(c) family-mean squared risk decomposition under target-matched fusion, and (d)--(f) native task performance and residualization candidate selection after task-aware calibration.}
    \label{fig:residualization_analysis}
\end{figure*}

\begin{figure*}[t]
    \centering
    \includegraphics[width=\linewidth]{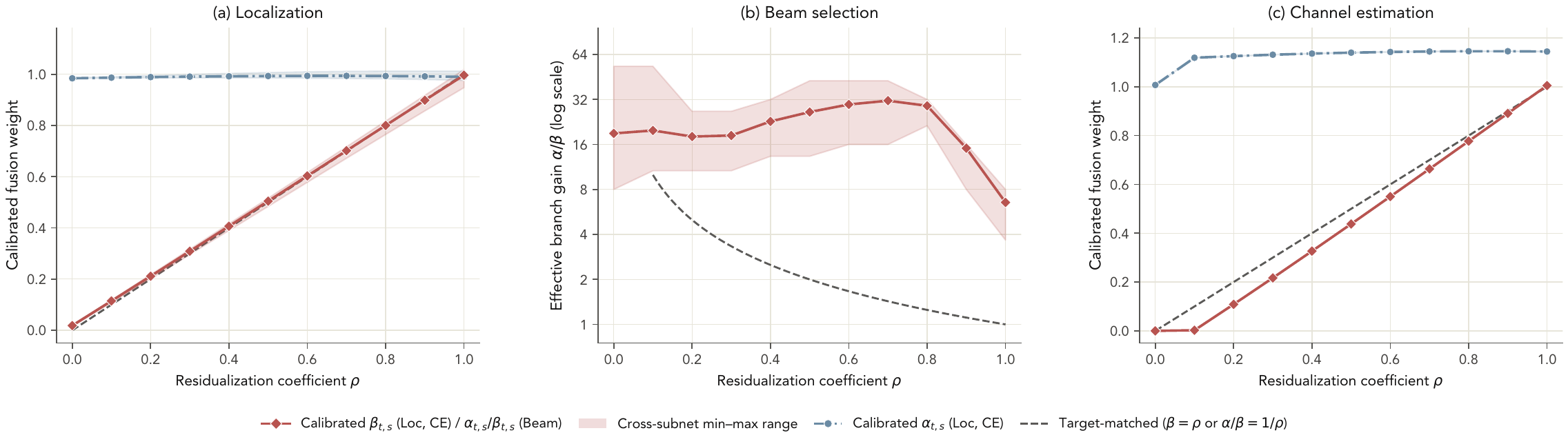}
    \caption{Comparison of task-aware calibrated coefficients and target-matched references under different residualization coefficients across three RAN tasks.}
    \label{fig:calibration_vs_target_matched}
\end{figure*}

Fig.~\ref{fig:residualization_analysis} illustrates the two-stage residualization selection after B4 using validation data from a representative run (seed 13). As shown in Fig.~\ref{fig:residualization_analysis}(a)--(c), increasing $\rho$ initially reduces the shared fitting error but introduces a quadratically increasing prediction heterogeneity penalty. Accounting for prediction heterogeneity shifts the squared-risk-optimal $\rho$ from 0.581 to 0.344, from 0.811 to 0.766, and from 0.755 to 0.724 for localization, beam selection, and channel estimation, respectively. The corresponding reductions of 40.8\%, 5.5\%, and 4.1\% are consistent with the relative heterogeneity ratios $V/E_A$ of 0.690, 0.058, and 0.043, where $V=V_4^{\mathrm{dev}}$ and $E_A=\mathbb{E}_4\|e_A\|_2^2$. These results corroborate the analysis in Section~III-D3 that stronger relative prediction heterogeneity favors a lower degree of residualization under TM fusion.

The resulting analytical references are included in the candidate set $\mathcal{P}_4=\{0,\hat{\rho}_{4,\mathrm{sq}}^\star,1\}$. As shown in Fig.~\ref{fig:residualization_analysis}(d)--(f), the final residualization coefficients are selected according to the calibrated family-mean native task risk. Localization and channel estimation retain the analytical references, yielding $\rho_4^\star=0.344$ and $0.724$, respectively. In contrast, beam selection favors direct target fitting with $\rho_4^\star=0$ over its analytical reference of 0.766, illustrating the discrepancy between the TM squared risk and the calibrated native task risk. For channel estimation, the calibrated validation NMSE varies by only 0.0174~dB over the evaluated residualization coefficients, indicating limited sensitivity to residualization after fusion calibration. The two-stage strategy thus enables the selection of a favorable residualization coefficient with at most three candidate evaluations per regularization value, achieving task performance comparable to that of dense grid search.

\subsubsection{Analysis of Task-Aware Fusion}

\begin{table*}[t]
    \centering
    \caption{Effectiveness of Task-Aware Calibration Across Three RAN Tasks Under Selected $\rho_t^\star$}
    \label{tab:calibration_comparison}
    \footnotesize
    \setlength{\tabcolsep}{4pt}
    \renewcommand{\arraystretch}{1.2}
    \begin{tabularx}{\textwidth}{llccccX}
        \toprule
        \textbf{Task}
        & \textbf{Strategy}
        & \shortstack{\textbf{Family}\\\textbf{Mean} $\downarrow$}
        & \shortstack{\textbf{Full}\\\textbf{Subnet} $\downarrow$}
        & \shortstack{\textbf{Smallest}\\\textbf{Subnet} $\downarrow$}
        & \shortstack{\textbf{Worst}\\\textbf{Subnet} $\downarrow$}
        & \textbf{Fusion Coefficients} \\
        \midrule

        \multirow{2}{*}{\shortstack[l]{Localization (m)\\\textcolor{black}{$\bar{\rho}_t^\star=0.353$}}}
        & Target-matched
        & \textcolor{black}{1.0567} & \textcolor{black}{1.0469} & \textcolor{black}{1.0930} & \textcolor{black}{1.0930}
        & \textcolor{black}{$\alpha=1.0,\ \bar{\beta}=0.353$} \\


        & Task-aware calibration
        & \textbf{\textcolor{black}{1.0537}} & \textbf{\textcolor{black}{1.0438}}
        & \textbf{\textcolor{black}{1.0802}} & \textbf{\textcolor{black}{1.0802}}
        & \textcolor{black}{$\alpha_s\in[0.986,1.002],\ \beta_s\in[0.346,0.369]$} \\

        \midrule

        \multirow{2}{*}{\shortstack[l]{Beam Selection (dB)\\\textcolor{black}{$\bar{\rho}_t^\star=0.256$}}}
        & Target-matched
        & \textcolor{black}{1.0253} & \textcolor{black}{1.0120} & \textcolor{black}{1.0491} & \textcolor{black}{1.0512}
        & \textcolor{black}{$\alpha=1.0,\ \bar{\beta}=0.256$} \\


        & Task-aware calibration
        & \textbf{\textcolor{black}{0.8146}} & \textbf{\textcolor{black}{0.8089}}
        & \textbf{\textcolor{black}{0.8045}} & \textbf{\textcolor{black}{0.8649}}
        & \textcolor{black}{$\alpha_s\in[10.7,58.7],\ \beta_s=1.0$} \\

        \midrule

        \multirow{2}{*}{\shortstack[l]{Channel estimation (dB)\\\textcolor{black}{$\bar{\rho}_t^\star=0.738$}}}
        & Target-matched
        & \textcolor{black}{$-8.4741$} & \textcolor{black}{$-8.4743$} & \textcolor{black}{$-8.4742$} & \textcolor{black}{$-8.4737$}
        & \textcolor{black}{$\alpha=1.0,\ \bar{\beta}=0.738$} \\


        & Task-aware calibration
        & \textbf{\textcolor{black}{$-8.4839$}} & \textbf{\textcolor{black}{$-8.4840$}}
        & \textbf{\textcolor{black}{$-8.4840$}} & \textbf{\textcolor{black}{$-8.4836$}}
        & \textcolor{black}{$\alpha_s\in[1.144,1.146],\ \beta_s\in[0.706,0.707]$} \\

        \bottomrule
    \end{tabularx}

    \vspace{2pt}
    \begin{minipage}{\textwidth}
        \footnotesize
        Target-matched fusion uses $(\alpha,\beta)=(1,\rho_t^\star)$, whereas task-aware calibration optimizes the fusion coefficients independently for each subnetwork using native task metrics on the validation sets. 
    \end{minipage}
\end{table*}
\begin{figure*}[t]
    \centering
    \includegraphics[width=\linewidth]{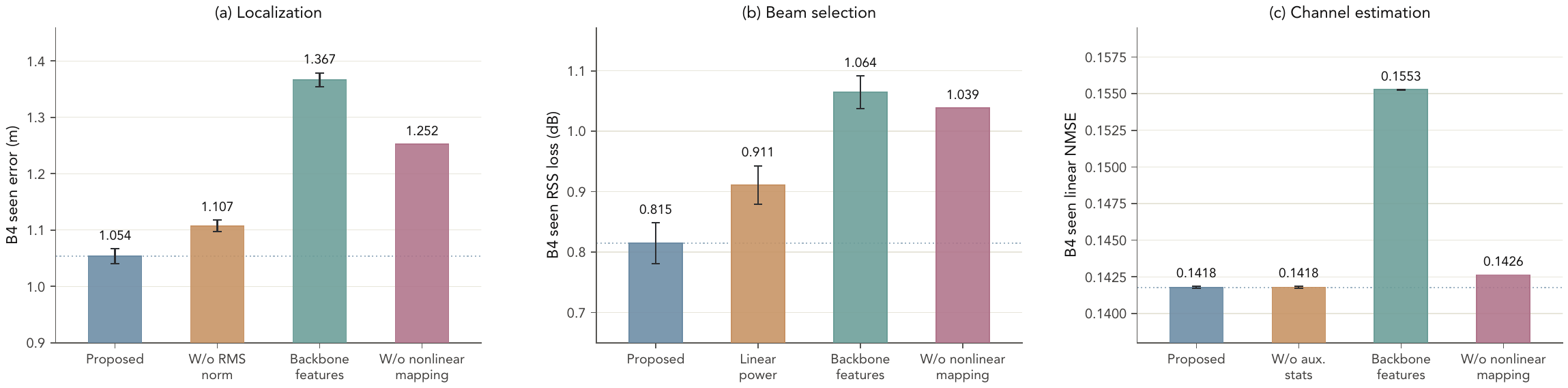}
    \caption{Ablation of physical measurement representations across three RAN tasks.}
    \label{fig:physical_ablation}
\end{figure*}

Fig.~\ref{fig:calibration_vs_target_matched} compares the task-aware calibrated fusion coefficients with their target-matched references under different residualization coefficients $\rho$, where the shaded regions indicate cross-subnetwork variation. For Beam Selection, we report the effective branch gain $\alpha_{t,s}/\beta_{t,s}$ because the beam selection decision is invariant to positive scaling of the fused prediction.

As shown in Fig.~\ref{fig:calibration_vs_target_matched}(a), the calibrated coefficients for localization closely follow the target-matched relationship $\alpha_{t,s}=1$ and $\beta_{t,s}=\rho$. In contrast, for beam selection, the calibrated branch gains are \textcolor{black}{6.7--21.3} times the target-matched reference at $\rho=0.5$, with substantial variation across subnetworks. For channel estimation, the calibrated $\alpha_{t,s}$ remains approximately \textcolor{black}{1.12--1.15} over most of the evaluated range, while the cross-subnetwork variation in fusion coefficients remains below 0.003. These observations indicate that the appropriate fusion configuration depends on both the native task metric and subnetwork prediction characteristics. Systematic deviations from the target-matched references further motivate calibrating the fusion coefficients according to native task metrics rather than directly adopting the theoretical reference.

Table~\ref{tab:calibration_comparison} compares TM fusion with task-aware calibration under the selected residualization coefficients. For localization, the calibrated coefficients remain close to the TM reference, with the family-mean error decreasing from \textcolor{black}{1.0567 to 1.0537}~m. For beam selection, task-aware calibration substantially reduces the family-mean RSS loss from \textcolor{black}{1.0253 to 0.8146}~dB by retaining pretrained predictions alongside the shared adaptation output, even when \textcolor{black}{$\rho_4^\star=0$ in two of the three seeds}. For channel estimation, calibration yields a marginal NMSE improvement from \textcolor{black}{$-8.4741$ to $-8.4839$}~dB. These results indicate that the TM reference provides a reasonable fusion configuration for the evaluated regression tasks, whereas task-aware calibration is particularly beneficial for beam selection, where the native decision-based metric differs from the quadratic fitting objective. The results further demonstrate that the residualization coefficient determines the construction of shared adaptation knowledge, while task-aware calibration determines how this knowledge is integrated with pretrained predictions.

\subsubsection{Ablation of Physical Measurement Representations}

Fig.~\ref{fig:physical_ablation} presents ablation results of different physical measurement representation designs across the three RAN tasks, evaluated using the B4 seen-domain performance. Replacing the proposed physical measurement representation with backbone-derived features consistently degrades task performance, demonstrating the effectiveness of constructing task-relevant adaptation representations directly from wireless physical measurements. Moreover, the varying impacts of RMS normalization, input transformation, auxiliary statistics, and nonlinear feature mapping indicate that representation design should account for the physical characteristics of different wireless measurements and the corresponding prediction tasks. These results support the use of subnetwork-independent physical representations as a common feature space for effective shared analytic adaptation.

\section{Conclusion}

In this paper, we have proposed PhyLiteAdapt, a compute-efficient continual adaptation framework for elastic RAN neural networks in evolving wireless environments. By constructing fixed, subnetwork-independent representations directly from wireless physical measurements, PhyLiteAdapt establishes a common adaptation space across heterogeneous elastic subnetworks. The proposed shared incremental analytic adaptation mechanism updates a common readout through accumulated sufficient statistics without historical training-data replay or backpropagation. Under common quadratic fitting conditions, we establish the optimality of the shared readout and characterize the sharing-induced excess fitting loss in terms of residualization and subnetwork prediction heterogeneity. Furthermore, the affine structure of the optimal readout separates readout learning from residualization selection, avoiding repeated high-dimensional fitting. Based on the analytical characterization of squared prediction risk under target-matched fusion, PhyLiteAdapt determines the residualization and fusion configurations according to native task metrics. Experiments on wireless localization, beam selection, and OFDM channel estimation demonstrate that PhyLiteAdapt maintains favorable performance--computation Pareto fronts across elastic subnetworks while substantially reducing cumulative update computation, demonstrating its potential for resource-constrained RAN systems.

\appendices
\section{Proof of Proposition~\ref{prop:shared_adaptation}}
\label{app:shared_adaptation_proof}

Fix $\rho\in[0,1]$ and suppress it in $J_{t,s}$, $W_{t,s}^\star$, and $W_t^\star$ as in Section~III-D3. We first establish the relationship between the shared and independently optimized readouts. For each $s \in \mathcal{S}$, the reference cross-correlation matrix is
\begin{equation}
    A_{t,s}=\sum_{j=0}^{t}\sum_{i=1}^{n_j}
    \xi_{t,j,i}\phi_{j,i}f_s^0(x_{j,i})^\top.
\end{equation}
From the mean prediction, the shared reference statistic is
\begin{equation}
    A_t=\frac{1}{K}\sum_{s\in\mathcal{S}}A_{t,s}.
\end{equation}
Under the common fitting conditions, all subnetworks share the same Gram matrix $G_t$, target cross-correlation matrix $Y_t$, and regularization coefficient $\lambda$. Following the analytic solution in~\eqref{eq:shared_analytic_solution}, the independently optimized readout is given by
\begin{equation}
    W_{t,s}^{\star}=H_t^{-1}(Y_t-\rho A_{t,s}),
\end{equation}
where $H_t = G_t + \lambda I_D$. Thus, the shared readout at $\rho$ is
\begin{equation}
\begin{aligned}
    W_t^{\star}
    &=H_t^{-1}(Y_t-\rho A_t)\\
    &=\frac{1}{K}\sum_{s\in\mathcal{S}}
      H_t^{-1}(Y_t-\rho A_{t,s})\\
    &=\frac{1}{K}\sum_{s\in\mathcal{S}}W_{t,s}^{\star},
\end{aligned}
\end{equation}
which establishes~\eqref{eq:shared_readout_optimality}.

We next characterize the sharing-induced fitting loss. Expanding the independent adaptation objective in~\eqref{eq:independent_objective} yields
\begin{equation}
\begin{aligned}
    J_{t,s}(W)
    ={}&\operatorname{tr}(W^\top H_tW)\\
    &-2\operatorname{tr}
      \left[W^\top(Y_t-\rho A_{t,s})\right]
      +\kappa_{t,s},
\end{aligned}
\end{equation}
where $\kappa_{t,s}$ is independent of $W$ for each fixed $\rho$. Since $Y_t-\rho A_{t,s}=H_tW_{t,s}^{\star}$, completing the square gives
\begin{equation}
    J_{t,s}(W)-J_{t,s}(W_{t,s}^{\star})
    =\|W-W_{t,s}^{\star}\|_{H_t}^{2}.
\end{equation}
Evaluating this identity at $W=W_t^{\star}$ and averaging over all subnetworks, we obtain
\begin{equation}
\begin{aligned}
    \Delta_t^{\mathrm{share}}(\rho)
    &=\frac{1}{K}\sum_{s\in\mathcal{S}}
      \left[J_{t,s}(W_t^{\star})-J_{t,s}(W_{t,s}^{\star})\right]\\
    &=\frac{1}{K}\sum_{s\in\mathcal{S}}
      \|W_{t,s}^{\star}-W_t^{\star}\|_{H_t}^{2},
\end{aligned}
\end{equation}
which proves~\eqref{eq:sharing_loss_exact}.

Finally, to establish an upper bound on the sharing-induced fitting loss, define $B_{t,s}=A_{t,s}-A_t$. The difference between the independently optimized readout and the shared readout is
\begin{equation}
    W_{t,s}^{\star}-W_t^{\star}
    =-\rho H_t^{-1}B_{t,s}.
\end{equation}
The matrices $B_{t,s}$ and $H_t$ are independent of $\rho$ when the features, training samples, fitting weights, and $\lambda$ are held fixed. It follows that
\begin{equation}
\begin{aligned}
    \Delta_t^{\mathrm{share}}(\rho)
    &=\frac{\rho^2}{K}\sum_{s\in\mathcal{S}}
      \operatorname{tr}(B_{t,s}^\top H_t^{-1}B_{t,s}) \\
    &=\rho^2\Delta_t^{\mathrm{share}}(1).
\end{aligned}
\end{equation}

Let $N_t=\sum_{j=0}^{t}n_j$ denote the total number of observed training samples. Construct the weighted feature matrix $X_t\in\mathbb{R}^{N_t\times D}$ and the weighted prediction difference matrix $F_{t,s}\in\mathbb{R}^{N_t\times q}$ by stacking the row vectors
\begin{equation}
    \sqrt{\xi_{t,j,i}}\phi_{j,i}^\top
\end{equation}
and
\begin{equation}
    \sqrt{\xi_{t,j,i}}
    \left(f_s^0(x_{j,i})-\bar{f}^{0}(x_{j,i})\right)^\top,
\end{equation}
respectively. By construction, $G_t=X_t^\top X_t$ and $B_{t,s}=X_t^\top F_{t,s}$. Therefore,
\begin{equation}
\begin{aligned}
    &\operatorname{tr}(B_{t,s}^\top H_t^{-1}B_{t,s})\\
    &\quad=\operatorname{tr}\left[
      F_{t,s}^\top X_t(X_t^\top X_t+\lambda I_D)^{-1}
      X_t^\top F_{t,s}\right].
\end{aligned}
\end{equation}
Let $d_k$ denote the nonzero singular values of $X_t$. The nonzero eigenvalues of $X_t(X_t^\top X_t+\lambda I_D)^{-1}X_t^\top$ are given by $d_k^2/(d_k^2+\lambda)$. Since $\lambda>0$, we have
\begin{equation}
    0\preceq X_t(X_t^\top X_t+\lambda I_D)^{-1}X_t^\top
    \preceq I_{N_t}.
\end{equation}
Consequently,
\begin{equation}
    \operatorname{tr}(B_{t,s}^\top H_t^{-1}B_{t,s})
    \leq\|F_{t,s}\|_F^2.
\end{equation}
Substituting the definition of $F_{t,s}$ yields
\begin{equation}
\begin{aligned}
    \Delta_t^{\mathrm{share}}(\rho)
    &\leq\frac{\rho^2}{K}
      \sum_{s\in\mathcal{S}}\|F_{t,s}\|_F^2\\
    &=\frac{\rho^2}{K}
      \sum_{s\in\mathcal{S}}\sum_{j=0}^{t}
      \sum_{i=1}^{n_j}\xi_{t,j,i}\\
    &\quad\times
      \left\|f_s^0(x_{j,i})-\bar{f}^{0}(x_{j,i})\right\|_2^2\\
    &=\rho^2 V_t^{\mathrm{tr}},
\end{aligned}
\end{equation}
which establishes~\eqref{eq:sharing_loss_bound} and completes the proof.
\hfill$\square$

\bibliographystyle{IEEEtran}
\bibliography{references}

\end{document}